\documentclass[10pt,letterpaper,twocolumn]{article}
\usepackage[T1]{fontenc}
\usepackage{newtxtext}
\usepackage[letterpaper,textwidth=7in,textheight=9.3in,top=0.78in,
            headheight=12pt,headsep=11pt,footskip=26pt,columnsep=0.32in]{geometry}
\usepackage{amsmath,amsfonts,booktabs,graphicx,placeins}
\usepackage{microtype}
\usepackage[font=small,labelfont=normalfont,skip=5pt]{caption}
\usepackage{titlesec}
\usepackage{enumitem}
\usepackage[authoryear,round]{natbib}
\usepackage{xcolor}
\definecolor{CodeMagenta}{HTML}{FF00FF}
\definecolor{ReferenceBlue}{HTML}{204F72}
\usepackage[pdfencoding=auto,colorlinks,linkcolor=ReferenceBlue,
            citecolor=ReferenceBlue,urlcolor=CodeMagenta,bookmarksnumbered=true]{hyperref}
\hypersetup{
  pdftitle={Beyond Observed Surfaces: Grounding Complete Object Geometry in 4D Scene Reconstruction},
  pdfauthor={Lei Yang, Yingchen Tian, Li Wang, Ziying Song, Shaoqing Xu, Haibao Yu, Jiahuan Zhang, Kaicheng Yu, Chen Lv},
  pdfsubject={Object-complete 4D scene reconstruction from RGB video}}
\graphicspath{{figures/}}
\setcitestyle{aysep={}}
\setlist[itemize]{leftmargin=1.35em,itemsep=2pt,topsep=4pt,parsep=0pt}
\titleformat{\section}{\large\bfseries}{\thesection}{.65em}{}
\titleformat{\subsection}{\normalsize\bfseries}{\thesubsection}{.65em}{}
\titleformat{\paragraph}[runin]{\normalsize\bfseries}{}{0pt}{}
\titlespacing*{\section}{0pt}{10pt plus 2pt minus 2pt}{4pt}
\titlespacing*{\subsection}{0pt}{8pt plus 1pt minus 1pt}{3pt}
\titlespacing*{\paragraph}{0pt}{5pt plus 1pt minus 1pt}{.55em}
\newcommand{\secondbest}[1]{\underline{#1}}
\begin{document}
\twocolumn[{%
  \begin{minipage}{\textwidth}
    \centering
    {\fontsize{18}{21}\selectfont\bfseries Beyond Observed Surfaces:\\
     Grounding Complete Object Geometry in 4D Scene Reconstruction\par}
    \vspace{9pt}
    {\large\bfseries
    Lei Yang\textsuperscript{1}, Yingchen Tian\textsuperscript{2},
    Li Wang\textsuperscript{3}, Ziying Song\textsuperscript{1}, Shaoqing Xu\textsuperscript{4},\\[2pt]
    Haibao Yu\textsuperscript{5}, Jiahuan Zhang\textsuperscript{6},
    Kaicheng Yu\textsuperscript{6*}, Chen Lv\textsuperscript{1*}\par}
    \vspace{5pt}
    {\small
    \textsuperscript{1}Nanyang Technological University\quad
    \textsuperscript{2}Huazhong University of Science and Technology\quad
    \textsuperscript{3}Beijing Institute of Technology\\
    \textsuperscript{4}Xiaomi Corporation\quad
    \textsuperscript{5}The University of Hong Kong\quad
    \textsuperscript{6}Westlake University\par}
    \vspace{10pt}
    \captionsetup{hypcap=false}
    \centering
    \includegraphics[width=\textwidth]{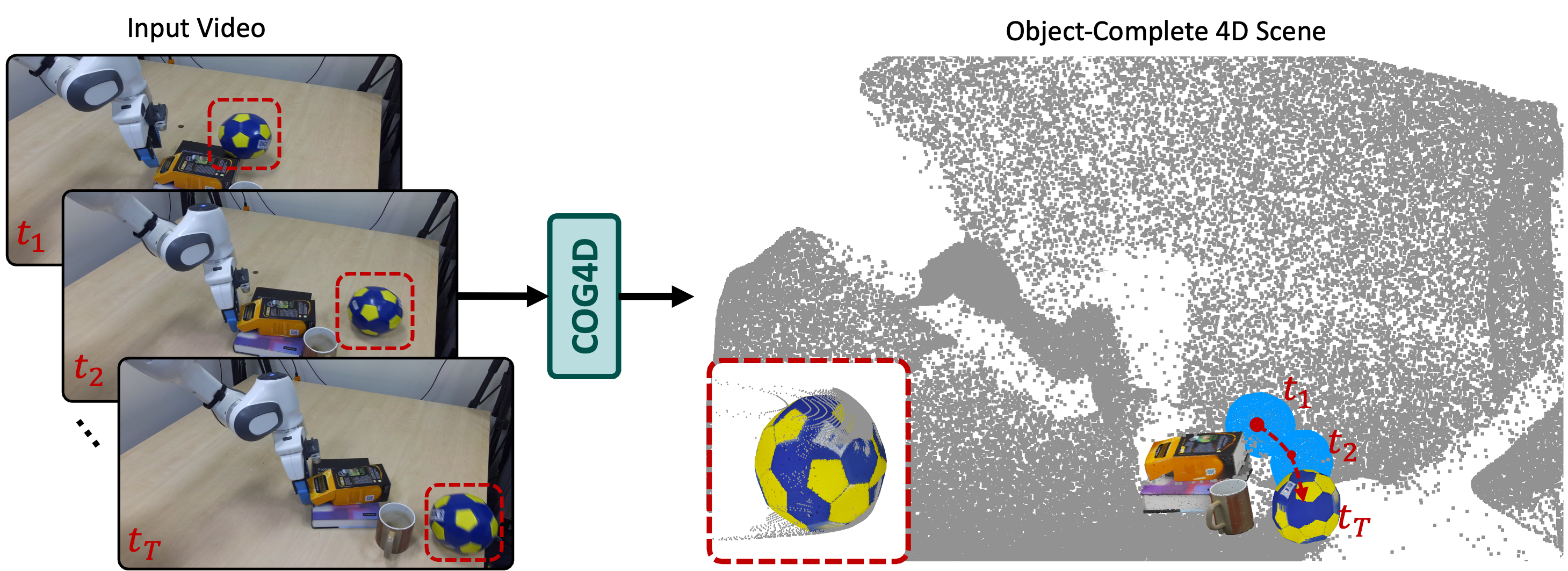}
    \captionof{figure}{Conceptual illustration of object-complete 4D scene
    reconstruction. Given an RGB video, COG4D represents each tracked object
    with one complete canonical geometry and one scene-relative scale, while
    estimating its time-varying pose in the reconstructed environment. The
    object therefore remains a persistent scene entity across $t_1$, $t_2$,
    and $t_T$; the inset visualizes its complete geometry, including
    prior-completed regions not supported by the input observations.}
    \label{fig:teaser}
  \end{minipage}
  \vspace{9pt}
}]
\begingroup
\renewcommand{\thefootnote}{\fnsymbol{footnote}}
\footnotetext[1]{Corresponding authors.}
\endgroup
\pdfbookmark[1]{Abstract}{abs}
\begin{abstract}
Embodied systems require dynamic scene representations in which objects retain
complete geometry, scene-relative size, and temporal state, rather than only
the surfaces visible in each frame. Existing 4D reconstruction recovers
increasingly coherent geometry and motion, but its completeness remains bounded
by input-supported surfaces. We present \textbf{COG4D}, an object-complete 4D
reconstruction framework that represents a scene as an observation-supported
environment and persistent object entities, each with one prior-completed
canonical geometry, one scene-relative scale, and time-varying poses. Given only
RGB video and object queries, \emph{Object-Aware Scene Decomposition} recovers
the environment and track-indexed partial observations, \emph{Track-Level Object
Completion} instantiates one canonical geometry per track, and
\emph{Correspondence-Guided Object Grounding} anchors these objects in the scene
using frozen, off-the-shelf models. A completed object is scale-ambiguous and
canonical, whereas its observations are already registered to the scene; our
framework bridges them by lifting render-indexed matches into object-to-scene 3D
correspondences, and \emph{Track-Level Joint Grounding} jointly estimates one
shared scale and a temporally regularized pose sequence. Across tabletop, robot
manipulation, and outdoor driving (Multi-Object, RH20T, and V2X-Real), our
method achieves the highest F-score under both object-aligned and scene-grounded
evaluation, improving scene-grounded F-score by up to 22\% relative over the
strongest baselines. Controlled analysis further shows that object completion
more than doubles object-aligned recall (0.3707 to 0.8946) and raises F-score to
0.9174, while Track-Level Joint Grounding raises scene-grounded F-score from
0.6770 to 0.8939. Interactive 4D reconstructions and videos are available on our
\href{https://yanglei18.github.io/COG4D-project/}{project~page}.
The code will be released on \href{https://github.com/yanglei18/COG4D}{GitHub}.
\end{abstract}

\section{Introduction}
\label{sec:introduction}

Reconstructing a dynamic scene requires more than recovering the surfaces
visible at each moment. When an object moves, turns away from the camera, or
becomes partially occluded, its visible evidence changes, but its complete
geometry and size should remain properties of the same object. A scene
representation intended for spatial reasoning or action should therefore
answer three questions: what is the complete spatial extent of each object,
how large is it relative to the surrounding scene, and where is it over time?
This motivates \emph{object-complete 4D scene reconstruction}: recovering an
observation-supported environment together with complete, persistent object
entities grounded in the same scene coordinate system. Such a representation
directly supports occlusion reasoning, interaction planning, scene editing,
and geometric replay (Fig.~\ref{fig:teaser}).

Recent 4D reconstruction methods recover increasingly coherent geometry,
camera motion, and long-range point trajectories
~\citep{zhang_monst3r_2025,feng_st4rtrack_2025,
karhade_any4d_2026,zhang_d4rt_2026}. Complet4R uses sequence context to recover
surfaces visible elsewhere in the input~\citep{wang_complet4r_2026}, while 4D
Primitive-M{\^a}ch{\'e} carries observed geometry across time as moving
primitives~\citep{mazur_4dpm_2026}. These advances improve temporal coverage,
but their completeness remains bounded by surfaces observed somewhere in the
video: aggregation and propagation preserve previously reconstructed
geometry, yet cannot recover object regions absent from the entire input.

Our central insight is to treat scene reconstruction and object completion as
complementary sources of geometry. Reconstruction supplies the
observation-supported environment and its shared coordinates; completion
supplies plausible object surfaces missing from the video; and tracking binds
partial observations to persistent identities. We accordingly factor each
tracked object into one prior-completed canonical geometry, one scene-relative
scale, and observation-dependent poses, so that geometry and scale describe the
object itself rather than any single observation. This creates a core interface
problem: a completed object is scale-ambiguous and lives in canonical
coordinates, whereas its partial observations are already registered to the
scene. Bridging the two---and keeping scale and pose consistent along each
track---is the central technical challenge.

We present \textbf{COG4D}, a three-stage framework driven only by an RGB video
and object queries and built entirely on frozen, off-the-shelf models.
\emph{Object-Aware Scene Decomposition} reconstructs the observed environment
and extracts track-indexed partial object observations;
\emph{Track-Level Object Completion} instantiates one complete canonical
geometry per track; and \emph{Correspondence-Guided Object Grounding} places
these objects consistently in the reconstructed scene. Grounding is the
key technical enabler: our framework lifts render-indexed matches into
object-to-scene 3D correspondence hypotheses and resolves them through Track-Level Joint
Grounding, which alternates state-conditioned hypothesis selection with joint
scale-and-pose refinement over the track. Because the scene-side evidence uses
the coordinates of the reconstructed environment, the grounded objects and
environment are directly composable. The current formulation targets
approximately rigid objects; unobserved surfaces are plausible predictions rather than
measurements, and the environment is not completed beyond observed evidence.

We evaluate COG4D on the Multi-Object Dataset, RH20T, and V2X-Real, spanning
tabletop motion, robot manipulation, and outdoor traffic. Across all three,
our method achieves the highest F-score under both object-aligned (geometry
alone) and scene-grounded (geometry plus placement) evaluation. Object completion more
than doubles object-aligned recall ($0.3707\rightarrow0.8946$), while
the full COG4D pipeline improves scene-grounded F-score by 0.1641 and 0.1341
on the two main benchmarks (up to 22\% relative over the strongest baseline). A
controlled analysis on Multi-Object isolates the contributions of object
completion and Track-Level Joint Grounding.
Our contributions are threefold:
\begin{itemize}
    \item We introduce an object-complete 4D reconstruction framework that
    represents a dynamic scene as an observation-supported environment and
    persistent object entities with one prior-completed canonical geometry,
    one scene-relative scale, and time-varying poses.
    \item We develop Correspondence-Guided
    Object Grounding, which turns
    scale-ambiguous canonical objects into persistent scene entities through
    render-indexed 3D lifting, state-conditioned hypothesis selection, and
    joint scale-and-pose refinement over the track.
    \item We provide separate object-aligned and scene-grounded evaluations
    across three real-world domains, together with controlled analyses that
    isolate object completion and Track-Level Joint Grounding.
\end{itemize}

\section{Related Work}

\paragraph{4D Scene Reconstruction.}

Dynamic neural fields and Gaussian representations model a scene as a
time-varying appearance and geometry field through scene-specific
optimization~\citep{pumarola_dnerf_2021,wu_4dgs_2024}. Recent geometry-first
systems instead recover explicit scene structure, camera motion, and
long-range 3D tracks directly from video~\citep{zhang_monst3r_2025,
feng_st4rtrack_2025,karhade_any4d_2026,zhang_d4rt_2026}. MonST3R handles
dynamic content, St4RTrack couples reconstruction with tracking, and Any4D
and D4RT target metric geometry and long-range trajectories. POMATO combines
pointmap matching with temporal motion~\citep{zhang_pomato_2025}, while
Trace Anything represents videos as 4D trajectory fields
~\citep{liu_traceanything_2026}. These methods provide explicit,
observation-grounded scene structure, but remain organized around
time-indexed image evidence.
Persistence-oriented approaches further propagate reconstructed geometry
across time. 4D Primitive-M{\^a}ch{\'e} groups reconstructed primitives into
moving entities~\citep{mazur_4dpm_2026}, whereas Complet4R uses sequence
context to recover surfaces occluded at one observation but visible at
another~\citep{wang_complet4r_2026}. Their completeness therefore remains
governed by temporal visibility: surfaces absent from the entire input cannot
be recovered. COG4D instead augments the observation-grounded scene with
complete object entities whose geometry and scale persist over time.

\paragraph{Object-Complete Reconstruction.}

Object completion uses learned shape priors to estimate geometry beyond
visible evidence. Point-cloud methods infer complete shapes from partial 3D
samples~\citep{yu_pointr_2021}, while image-conditioned methods recover amodal
geometry from natural images. ZeroShape-W and Amodal3R improve robustness to
sparse or occluded evidence~\citep{cho_zeroshapew_2025,wu_amodal3r_2025},
SAM~3D predicts textured object geometry from a masked image
~\citep{chen_sam3d_2026}, and NOVA3R supports non-pixel-aligned reconstruction
from unposed images~\citep{chen_nova3r_2026}. These methods provide plausible
missing surfaces, but typically produce object-centric geometry without
determining its scene-relative scale, placement, or motion.
Object-level mapping more directly integrates shape estimation with scene
alignment. FroDO and NodeSLAM jointly optimize object shape and pose over
multiple observations~\citep{runz_frodo_2020,sucar_nodeslam_2020}. Other
methods recover occluded geometry and object motion in RGB-D or multi-view
settings~\citep{muller_seeing_2021,xu_complete_mapping_2022}, while InstaScene
reconstructs complete, scene-aligned instances in static scenes
~\citep{yang_instascene_2025}. Beyond persistent rigid geometry, 4DComplete
and Motion2VecSets recover time-varying or deformable shapes from partial 3D
sequences~\citep{li_4dcomplete_2021,cao_motion2vecsets_2024}.
For approximately rigid objects, our approach grounds a fixed, pre-completed
canonical geometry per track: unlike object-level mapping that jointly optimizes shape and
pose, often from depth or category priors, it bridges the canonical and scene
spaces under an unknown object-to-scene transform by lifting render-to-observation
matches into 3D correspondences and jointly solving one track-level scale and
pose sequence.

\section{Method}
\label{sec:method}
\begin{figure*}[t]
  \centering
  \includegraphics[width=\textwidth]{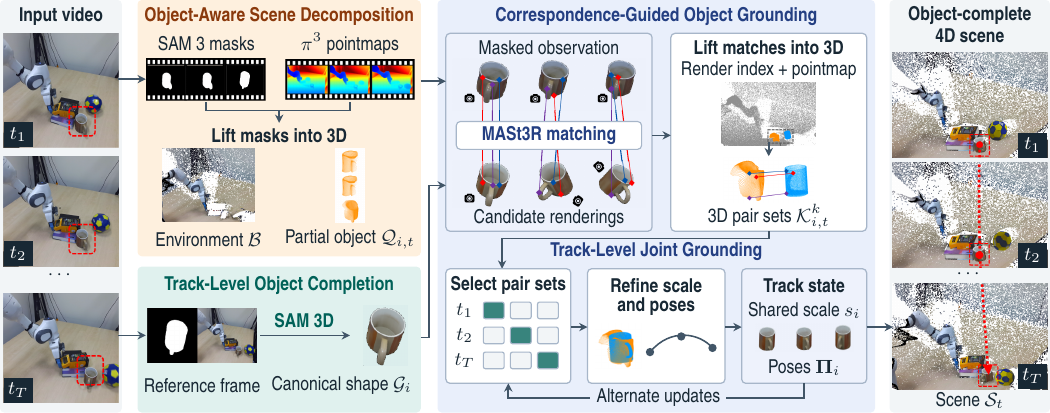}
  \caption{COG4D framework.
  Object-Aware Scene Decomposition reconstructs the observation-supported
  environment $\mathcal{B}$ and lifts tracked masks into partial object
  observations $\mathcal{Q}_{i,t}$. Track-Level Object Completion instantiates
  one complete canonical geometry $\mathcal{G}_i$ for each track.
  Correspondence-Guided Object Grounding constructs candidate object-to-scene
  3D correspondence sets and alternates state-conditioned hypothesis selection
  with joint scale-and-pose refinement. The resulting persistent object state
  $\mathcal{E}_i=(\mathcal{G}_i,s_i,\Pi_i)$ is composed with
  $\mathcal{B}$ to produce an object-complete, scene-grounded, and temporally
  persistent 4D scene.}
  \label{fig:overview}
\end{figure*}

\subsection{Problem Definition}
\label{sec:problem_definition}

Given an RGB video $\mathcal{V}=\{I_t\}_{t=1}^{T}$ and object queries
$\mathcal{P}$, we reconstruct an object-complete 4D scene as
\begin{equation}
    \begin{gathered}
        \operatorname{COG4D}(\mathcal{V},\mathcal{P})
        =
        \left(
            \mathcal{B},
            \{\mathcal{E}_i\}_{i=1}^{N}
        \right),\\
        \mathcal{E}_i
        =
        \left(
            \mathcal{G}_i,
            s_i,
            \boldsymbol{\Pi}_i
        \right),
        \quad
        \boldsymbol{\Pi}_i
        =
        \left\{
            (\mathbf{R}_{i,t},\mathbf{t}_{i,t})
        \right\}_{t\in\mathcal{O}_i}.
    \end{gathered}
    \label{eq:entity_representation}
\end{equation}
Here, $\mathcal{P}$ denotes the prompts that identify the objects of interest,
and $N$ is the number of retained tracks. The video has $T$ frames, of
which figures show representative times $t_1,t_2,t_T$, where $t_T$ is the final
observation ($t\!=\!T$).
The output contains an observed environment $\mathcal{B}$ and one persistent
state $\mathcal{E}_i$ for each tracked object. The state stores a complete
canonical geometry $\mathcal{G}_i$, one scene-relative scale $s_i>0$, and a
pose sequence $\boldsymbol{\Pi}_i$. The set $\mathcal{O}_i$ indexes the
observations at which object $i$ is grounded, with
$\mathbf{R}_{i,t}\in\mathrm{SO}(3)$ and
$\mathbf{t}_{i,t}\in\mathbb{R}^{3}$. A canonical point $\mathbf{x}$ is
instantiated in the scene by
\begin{equation}
    \mathbf{A}_{i,t}(\mathbf{x})
    =
    s_i\mathbf{R}_{i,t}\mathbf{x}+\mathbf{t}_{i,t}.
    \label{eq:canonical_to_scene}
\end{equation}
Thus, geometry and scale belong to the object record, while pose varies over
time, assuming each retained object is approximately rigid, so that a
single similarity transform $\mathbf{A}_{i,t}$ explains it at every supported
observation. Only the object layer is completed: $\mathcal{G}_i$ may include
plausible surfaces absent from the input, whereas $\mathcal{B}$ retains
observation-supported geometry.

\paragraph{Method Overview.}
\label{sec:method_overview}

COG4D combines reconstruction and generation in three stages
(Fig.~\ref{fig:overview}). \emph{Object-Aware Scene Decomposition} uses SAM~3
to obtain tracked masks~\citep{carion_sam3_2026} and $\pi^3$ to recover
registered pointmaps and camera poses~\citep{wang_pi3_2026}; lifting the masked
and complementary pointmap regions yields the observed environment
$\mathcal{B}$ and partial object observations $\{\mathcal{Q}_{i,t}\}$.
\emph{Track-Level Object Completion} applies SAM~3D
to a selected masked reference to instantiate one canonical geometry
$\mathcal{G}_i$ per track~\citep{chen_sam3d_2026}.
\emph{Correspondence-Guided Object Grounding} uses MASt3R to match masked
observations with candidate renderings of $\mathcal{G}_i$
~\citep{leroy_mast3r_2024}, lifts these matches into canonical-to-scene 3D
correspondences, and recovers $(s_i,\boldsymbol{\Pi}_i)$ through Track-Level
Joint Grounding. The resulting state $\mathcal{E}_i$ is composed with
$\mathcal{B}$ to form $\{\mathcal{S}_t\}$. All foundation models remain frozen;
our contributions lie in the object-complete representation, correspondence
interface, and track-level grounding rather than in the pretrained components
themselves.

\subsection{Object-Aware Scene Decomposition}
\label{sec:scene_decomposition}

The first stage extracts scene-level geometric evidence and persistent object
tracks:
\begin{equation}
    \begin{aligned}
        \left\{
            \mathbf{P}_t,\mathbf{C}_t
        \right\}_{t=1}^{T}
        &=
        \Phi_{\mathrm{scene}}(\mathcal{V}),\\
        \left\{
            \mathbf{M}_{i,t}
        \right\}_{i,t}
        &=
        \Phi_{\mathrm{track}}(\mathcal{V},\mathcal{P}).
    \end{aligned}
    \label{eq:frontend_outputs}
\end{equation}
Here, $\mathbf{P}_t:\Omega\rightharpoonup\mathbb{R}^{3}$ is the valid
pointmap in the current camera frame, $\mathbf{C}_t\in\mathrm{SE}(3)$ maps
camera-frame points to the shared scene frame, and
$\mathbf{M}_{i,t}:\Omega\rightarrow\{0,1\}$ is the mask of object track $i$.
The symbol $\Omega$ denotes the image lattice. Pointmap confidence and
validity processing are absorbed into the domain of $\mathbf{P}_t$.
Let
$\mathbf{M}^{\mathrm{fg}}_t=\bigvee_i\mathbf{M}_{i,t}$ denote the union of
the queried object masks. Lifting masked pixels through the pointmaps gives
the partial object observations, while the complementary points form the
observed environment:
\begin{equation}
    \begin{aligned}
        \mathcal{Q}_{i,t}
        &=
        \left\{
            \mathbf{C}_t\!\left(\mathbf{P}_t(\mathbf{u})\right)
            \,\middle|\,
            \mathbf{M}_{i,t}(\mathbf{u})=1
        \right\},\\
        \mathcal{B}
        &=
        \operatorname{Fuse}_{t=1}^{T}
        \left\{
            \mathbf{C}_t\!\left(\mathbf{P}_t(\mathbf{u})\right)
            \,\middle|\,
            \mathbf{M}^{\mathrm{fg}}_t(\mathbf{u})=0
        \right\}.
    \end{aligned}
    \label{eq:scene_decomposition}
\end{equation}
The environment layer is assumed static once the queried dynamic regions
are removed, so we assume the queries cover the moving objects; unqueried
dynamic regions would otherwise contaminate $\mathcal{B}$.

\subsection{Track-Level Object Completion}
\label{sec:object_completion}

The partial observations in Eq.~\eqref{eq:scene_decomposition} cannot contain
surfaces that remain hidden throughout the input. We therefore instantiate one
complete canonical geometry for each track.

\paragraph{Reference Observation.}
For object $i$, we rank candidate frames by the number of valid 3D points
within the object mask. We use the first frame in this order that passes
the input checks as $r_i$. If none qualifies, we skip completion for that track.

\paragraph{Canonical Object Geometry.}
The completion interface receives the reference image, its object mask, and
the corresponding pointmap:
\begin{equation}
    \left(
        \mathcal{G}_i,
        \boldsymbol{\Theta}_i^{\mathrm{ref}}
    \right)
    =
    \Phi_{\mathrm{comp}}
    \left(
        I_{r_i},
        \mathbf{M}_{i,r_i},
        \mathbf{P}_{r_i}
    \right).
    \label{eq:object_completion}
\end{equation}
The colored mesh $\mathcal{G}_i$ combines image-supported surfaces with
surfaces inferred by the object prior; the latter are plausible completions,
not direct measurements. The auxiliary output
$\boldsymbol{\Theta}_i^{\mathrm{ref}}$ collects the completion model's coarse
reference-view placement cues that seed the subsequent correspondence
search. Completion is performed once per track: every observation is grounded
using the same $\mathcal{G}_i$.

\subsection{Correspondence-Guided Object Grounding}
\label{sec:object_grounding}

The complete geometry $\mathcal{G}_i$ is defined in a canonical coordinate
system, whereas each $\mathcal{Q}_{i,t}$ is a partial observation in the
reconstructed scene. The two representations share neither a pixel
parameterization nor a metric frame. We first construct candidate-specific
object-to-scene correspondences, and then use them to jointly ground the
complete object over its entire track. Here, \emph{grounding} means geometric
registration into the reconstructed scene; it does not impose contact,
support, or collision constraints.

\paragraph{Cross-View Correspondence Construction.}
The completion cues, reconstructed camera poses, and mask-supported pointmaps
provide a coarse canonical-to-scene similarity
$\mathbf{H}_{i,t}^{\mathrm{init}}\in\operatorname{Sim}(3)$ for each supported
observation. It transports the reference-view cues through the reconstructed
camera geometry and recenters the object on the track's scene points, placing
it only within the capture range of rendering and matching. The final scale
and pose are not fixed by this initialization.

A rendering from a single initialized view may differ substantially from the
observed object. We keep the masked observation
$U_{i,t}=I_t\odot\mathbf{M}_{i,t}$ fixed and render $\mathcal{G}_i$ under a
small set of relative-view hypotheses $\{\mathbf{V}_k\}_{k=1}^{K}$. We define
$\mathbf{V}_k$ as a virtual-camera transform, so that
$\mathbf{V}_k\circ\mathbf{C}_t^{-1}\circ
\mathbf{H}_{i,t}^{\mathrm{init}}$ maps canonical points into candidate camera
$k$:
\begin{equation}
    \begin{aligned}
        \left(
            W_{i,t}^{k},
            \mathbf{Z}_{i,t}^{k}
        \right)
        &=
        \operatorname{Render}
        \left(
            \mathcal{G}_i;
            \mathbf{V}_k
            \circ\mathbf{C}_t^{-1}
            \circ\mathbf{H}_{i,t}^{\mathrm{init}}
        \right),\\
        \mathcal{M}_{i,t}^{k}
        &=
        \Phi_{\mathrm{match}}
        \left(
            U_{i,t},W_{i,t}^{k}
        \right).
    \end{aligned}
    \label{eq:cross_view_matching}
\end{equation}
For candidate $k$, $W_{i,t}^{k}$ is the rendered RGB image and
$\mathbf{Z}_{i,t}^{k}:\Omega\rightharpoonup\mathbb{R}^{3}$ is a
canonical-point lookup derived from the renderer's point-index buffer: it
returns the canonical 3D point that produced each valid rendered pixel. The
matcher returns confident weighted pixel pairs
$(\mathbf{u},\widetilde{\mathbf{u}},w)$ between the real observation and the
candidate rendering. We absorb match-confidence and endpoint-validity
filtering into $\Phi_{\mathrm{match}}$, so every retained observed and rendered
endpoint admits a valid scene-point and canonical-point lookup, respectively.
\emph{Object-to-scene 3D correspondence lifting.}
For each valid 2D match, the rendered endpoint is lifted through the
canonical-point lookup and the observed endpoint through the scene pointmap:
\begin{equation}
    \begin{gathered}
        \mathbf{x}_{i,t}^{k}(\widetilde{\mathbf{u}})
        =
        \mathbf{Z}_{i,t}^{k}(\widetilde{\mathbf{u}}),
        \qquad
        \mathbf{y}_{t}(\mathbf{u})
        =
        \mathbf{C}_t\!\left(\mathbf{P}_t(\mathbf{u})\right),\\
        \mathcal{K}_{i,t}^{k}
        =
        \left\{
            \left(
                \mathbf{x}_{i,t}^{k}(\widetilde{\mathbf{u}}),
                \mathbf{y}_{t}(\mathbf{u}),
                w
            \right)
            \,\middle|\,
            (\mathbf{u},\widetilde{\mathbf{u}},w)
            \in\mathcal{M}_{i,t}^{k}
        \right\}.
    \end{gathered}
    \label{eq:cross_view_lifting}
\end{equation}
Every element of $\mathcal{K}_{i,t}^{k}$ therefore directly links the canonical
object to the reconstructed scene.

\paragraph{Track-Level Joint Grounding.}
Single observations may support several plausible render-to-image matches,
especially under occlusion, symmetry, or a large pose discrepancy. Resolving
each observation in isolation can therefore make the selected evidence, scale,
and pose vary inconsistently over time. We instead treat candidate identities
as latent assignments used to estimate the persistent state in
Eq.~\eqref{eq:entity_representation}.
The canonical geometry $\mathcal{G}_i$ and scale $s_i$ are shared by the full
track, while $\boldsymbol{\Pi}_i$ contains its observation-dependent poses.
The discrete variable $k_{i,t}\in\{1,\ldots,K\}$ selects one candidate
correspondence set for observation $t$.

Each $(\mathbf{x},\mathbf{y},w)\in\mathcal{K}_{i,t}^{k}$ associates a
canonical point with a scene point and confidence $w$. Under the current
object state, its residual is
$d_{i,t}(\mathbf{x},\mathbf{y})=
\|s_i\mathbf{R}_{i,t}\mathbf{x}+\mathbf{t}_{i,t}-\mathbf{y}\|_2$.
For a candidate with valid support, we define the normalized geometric cost
\begin{equation}
    E_{i,t}^{k}
    \left(
        s_i,\mathbf{R}_{i,t},\mathbf{t}_{i,t}
    \right)
    =
    \frac{
        \sum_{\mathcal{K}_{i,t}^{k}}
        w\,\rho_{\mathrm{geo}}\!\left(d_{i,t}(\mathbf{x},\mathbf{y})\right)
    }{
        \sum_{\mathcal{K}_{i,t}^{k}}w+\epsilon
    }.
    \label{eq:candidate_geometric_cost}
\end{equation}
Here, $\rho_{\mathrm{geo}}$ is a robust geometric loss and $\epsilon>0$ is a small constant for
numerical stability; each sum ranges over
$(\mathbf{x},\mathbf{y},w)\in\mathcal{K}_{i,t}^{k}$. Normalization makes costs
comparable across candidates with different correspondence counts. We define
the supported candidate indices as
$\mathcal{C}_{i,t}=\{k\in\{1,\ldots,K\}\mid
\mathcal{K}_{i,t}^{k}\neq\emptyset\}$ and take the grounding domain
$\mathcal{O}_i=\{t\mid\mathcal{C}_{i,t}\neq\emptyset\}$ as the observations that
admit a valid candidate, which already requires mask-supported 3D evidence.
We assign no pose to object $i$ at observations outside $\mathcal{O}_i$.
To regularize the pose trajectory, for a pair $(a,b)$ we define
$\mathbf{v}_{i,a,b}=(\mathbf{t}_{i,b}-\mathbf{t}_{i,a})/\Delta_{a,b}$ and
$\boldsymbol{\omega}_{i,a,b}=
\operatorname{Log}^{\vee}(\mathbf{R}_{i,b}\mathbf{R}_{i,a}^{\mathsf{T}})
/\Delta_{a,b}$. Over consecutive observation triplets
$(a,b,c)\in\mathcal{N}_i$, we penalize changes in these motion increments:
\begin{equation}
    \begin{aligned}
        E_{\mathrm{temp},i}
        \left(\boldsymbol{\Pi}_i\right)
        &=
        \sum_{(a,b,c)\in\mathcal{N}_i}
        \eta_{i,a,b,c}
        \bigg[
            \rho_{\mathrm{trans}}\!\left(
                \left\|\mathbf{v}_{i,b,c}-\mathbf{v}_{i,a,b}\right\|_2
            \right)\\
        &\qquad\qquad+
            \beta_{\mathrm{rot}}
            \rho_{\mathrm{rot}}\!\left(
                \left\|
                    \boldsymbol{\omega}_{i,b,c}
                    -\boldsymbol{\omega}_{i,a,b}
                \right\|_2
            \right)
        \bigg].
    \end{aligned}
    \label{eq:temporal_consistency}
\end{equation}
Here, $\operatorname{Log}^{\vee}:\mathrm{SO}(3)\rightarrow\mathbb{R}^{3}$
returns the axis--angle vector, $\Delta_{a,b}$ is the elapsed time, and the
fixed weight $\eta_{i,a,b,c}\geq0$ is independent of candidate identity.
The penalties $\rho_{\mathrm{trans}}$ and $\rho_{\mathrm{rot}}$ use
term-specific scales, while $\beta_{\mathrm{rot}}$ balances translation and
rotation. This weak prior suppresses unsupported motion changes without
overriding reliable geometric evidence.

Let $\mathbf{k}_i=\{k_{i,t}\}_{t\in\mathcal{O}_i}$ collect the candidate
assignments and let $\alpha_{i,t}\in(0,1]$ denote a fixed observation
confidence independent of candidate identity. Track-Level Joint Grounding optimizes
\begin{equation}
    \begin{aligned}
        \mathcal{L}_i
        \left(s_i,\boldsymbol{\Pi}_i,\mathbf{k}_i\right)
        ={}&
        \sum_{t\in\mathcal{O}_i}
        \alpha_{i,t}
        E_{i,t}^{k_{i,t}}
        \left(s_i,\mathbf{R}_{i,t},\mathbf{t}_{i,t}\right)\\
        &+
        \lambda_{\mathrm{temp}}
        E_{\mathrm{temp},i}
        \left(\boldsymbol{\Pi}_i\right),
        \qquad s_i>0.
    \end{aligned}
    \label{eq:track_joint_grounding}
\end{equation}
All data terms act on the same $\mathcal{G}_i$ and jointly constrain one
track-level scale, while the temporal term regularizes only the pose sequence.
We initialize the continuous state
$(s_i^{(0)},\boldsymbol{\Pi}_i^{(0)})$ from
$\{\mathbf{H}_{i,t}^{\mathrm{init}}\}$ and a robust
$\operatorname{Sim}(3)$ seed, then solve
Eq.~\eqref{eq:track_joint_grounding} by alternating state-conditioned
hypothesis selection with joint scale-and-pose refinement:
\begin{equation}
    \begin{aligned}
        k_{i,t}^{(n+1)}
        &\in
        \arg\min_{k\in\mathcal{C}_{i,t}}
        E_{i,t}^{k}
        \left(
            s_i^{(n)},
            \mathbf{R}_{i,t}^{(n)},
            \mathbf{t}_{i,t}^{(n)}
        \right),\\
        \left(
            s_i^{(n+1)},
            \boldsymbol{\Pi}_i^{(n+1)}
        \right)
        &\leftarrow
        \operatorname{Refine}\!\left(
            \begin{gathered}
                \mathcal{L}_i
                \left(\cdot,\cdot,\mathbf{k}_i^{(n+1)}\right);\\[-2pt]
                s_i^{(n)},\boldsymbol{\Pi}_i^{(n)}
            \end{gathered}
        \right).
    \end{aligned}
    \label{eq:state_conditioned_updates}
\end{equation}
For $\mathcal{C}_{i,t}\neq\emptyset$, the first update selects the
correspondence hypothesis that best agrees with the current track state; the
positive, candidate-independent $\alpha_{i,t}$ does not change this argmin. With the
assignments fixed, the second update jointly refines the shared scale and pose
sequence. Although the temporal prior does not score candidate indices, it
shapes $\boldsymbol{\Pi}_i^{(n+1)}$, which conditions the next assignment.

\paragraph{4D Scene Composition.}
After grounding, we place the complete canonical geometry $\mathcal{G}_i$ in
the scene at observation $t$ using the transform already defined in
Eq.~\eqref{eq:canonical_to_scene}:
\begin{equation}
    \mathcal{G}_{i,t}^{\mathrm{scene}}
    =
    \mathbf{A}_{i,t}\!\left(\mathcal{G}_i\right).
    \label{eq:scene_grounding}
\end{equation}
Here, $\mathbf{A}_{i,t}$ is applied pointwise to every 3D point in
$\mathcal{G}_i$. The object-complete scene at observation $t$ is
\begin{equation}
    \mathcal{S}_t
    =
    \mathcal{B}
    \cup
    \bigcup_{i:\,t\in\mathcal{O}_i}
    \mathcal{G}_{i,t}^{\mathrm{scene}}.
    \label{eq:scene_composition}
\end{equation}
The union denotes geometric composition; the environment and object records
remain separate.

\section{Experiments}
\label{sec:experiments}

Our experiments address two questions: (1) whether our approach reconstructs
accurate, high-coverage object geometry independently of scene placement, and
(2) whether the completed objects are correctly grounded in the scene
coordinate system.
We report the main comparisons on the Multi-Object Dataset and RH20T; additional outdoor evaluation on V2X-Real is provided in the supplementary material.

\subsection{Experimental Setup}
\label{sec:experimental_setup}

\paragraph{Datasets.}
We conduct the main reconstruction evaluation on two real-world benchmarks covering tabletop multi-object motion and robot manipulation. The \emph{Multi-Object Dataset} contains the seven dynamic sequences introduced by 4DPM~\citep{mazur_4dpm_2026}; from RH20T~\citep{fang2024rh20t}, we select 100 sequences. We additionally evaluate transfer to outdoor traffic scenes on V2X-Real~\citep{xiang2024v2xreal}; its full evaluation details and results are provided in the supplementary material. For a controlled comparison, all methods receive the same designated RGB stream. Additional calibrated views and reference sensors are used only by the evaluator to construct reference-supported geometry; they are not available to the reconstruction methods. Section~\ref{sec:supp_protocol} of the supplementary material details dataset selection and reference construction.

\paragraph{Baselines and implementation.}
We compare with the observed $\pi^3$ foreground~\citep{wang_pi3_2026},
St4RTrack~\citep{feng_st4rtrack_2025},
4DPM~\citep{mazur_4dpm_2026},
POMATO~\citep{zhang_pomato_2025}, and
Trace Anything~\citep{liu_traceanything_2026}. All outputs are converted to
the common point-set representation required by the evaluator, using the same
object-query privileges and evaluation observations. Our method uses the frozen
pretrained components described in the method overview and one configuration
across datasets.

\paragraph{Evaluation protocol.}
Object-aligned (OA) evaluation fits a similarity transform to each object observation, measuring surface geometry independently of scene placement. Scene-grounded (SG) evaluation allows only one sequence-level similarity alignment, estimated from shared static geometry and applied to all objects and frames, thereby preserving errors in geometry, scale, position, and orientation. On the Multi-Object Dataset and RH20T, OA and SG use thresholds of $1\,\mathrm{cm}$ and $3\,\mathrm{cm}$, respectively. Since they differ in both alignment freedom and tolerance, scores are compared only within the same dataset and protocol. We evaluate every observation with reference geometry. Missing predictions and failed alignments receive zero accuracy, recall, and F-score. We macro-average scores over observations, tracks, and sequences.

\begin{figure*}[t]
  \centering
  \includegraphics[width=\textwidth]{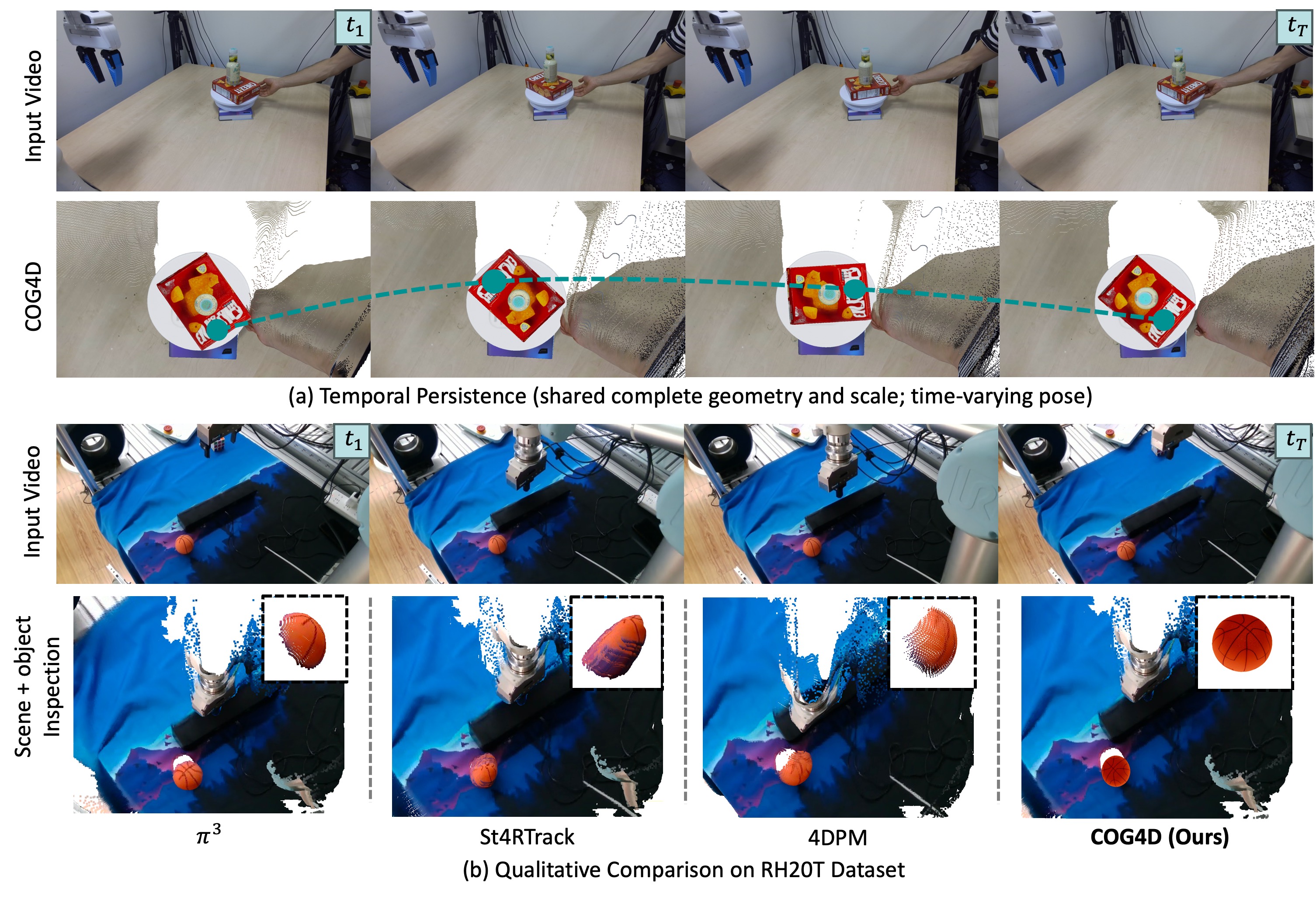}
  \caption{Qualitative results on the Multi-Object and RH20T datasets.
  (a) Multi-Object Dataset. The upper block presents chronologically
  ordered input observations (top) and COG4D reconstructions rendered from a
  common output viewpoint (bottom).
  These reconstructions retain one canonical object geometry and a track-shared
  scale from $t_1$ to $t_T$. Cyan markers denote the object center at each observation,
  and the dashed curve serves only as a visual guide to temporal order.
  (b) RH20T. The lower block shows input observations above and compares
  $\pi^3$, St4RTrack, 4DPM, and COG4D from left to right below. Insets magnify
  the reconstructed target-object geometry.}
  \label{fig:qualitative_results}
\end{figure*}

\begin{table}[t]
    \centering
    \begingroup
    \small
    \setlength{\tabcolsep}{1.5pt}
    \begin{tabular*}{\linewidth}{@{\extracolsep{\fill}}lcccccc@{}}
        \toprule
        Method
        & \multicolumn{3}{c}{\shortstack{Object-Aligned\\Geometry}}
        & \multicolumn{3}{c}{\shortstack{Scene-Grounded\\Geometry}} \\
        \cmidrule(lr){2-4}
        \cmidrule(l){5-7}
        & Acc.\,$\uparrow$
        & Rec.\,$\uparrow$
        & F-score$\uparrow$
        & Acc.\,$\uparrow$
        & Rec.\,$\uparrow$
        & F-score$\uparrow$ \\
        \midrule
        $\pi^3$ foreground
        & \secondbest{0.8837} & 0.3707 & 0.5071
        & 0.4770 & 0.4940 & 0.4722 \\
        St4RTrack
        & 0.3585 & 0.6792 & 0.4630
        & 0.4584 & 0.5182 & 0.4605 \\
        4DPM
        & 0.7195 & \textbf{0.9000} & \secondbest{0.7948}
        & \secondbest{0.7917} & \secondbest{0.7008} & \secondbest{0.7298} \\
        POMATO
        & 0.4668 & 0.8071 & 0.5864
        & 0.5989 & 0.6335 & 0.5875 \\
        Trace Anything
        & 0.3773 & 0.6946 & 0.4817
        & 0.7815 & 0.6370 & 0.6693 \\
        \textbf{COG4D (Ours)}
        & \textbf{0.9420} & \secondbest{0.8946} & \textbf{0.9174}
        & \textbf{0.8911} & \textbf{0.8967} & \textbf{0.8939} \\
        \bottomrule
    \end{tabular*}
    \endgroup
    \caption{
        Quantitative comparison on the Multi-Object Dataset. Object-aligned
        (OA) geometry is evaluated at $1\,\mathrm{cm}$, whereas
        scene-grounded (SG) geometry is evaluated at $3\,\mathrm{cm}$.
        OA removes object-level similarity ambiguity, while SG retains errors
        in scene-relative object scale and pose. The SG columns report the
        dynamic-object scores. Scores are compared within each protocol.
        Best and second-best per column are shown in bold and underlined.
    }
    \label{tab:multi_object_results}
\end{table}

\begin{table}[t]
    \centering
    \begingroup
    \small
    \setlength{\tabcolsep}{1.5pt}
    \begin{tabular*}{\linewidth}{@{\extracolsep{\fill}}lcccccc@{}}
        \toprule
        Method
        & \multicolumn{3}{c}{\shortstack{Object-Aligned\\Geometry}}
        & \multicolumn{3}{c}{\shortstack{Scene-Grounded\\Geometry}} \\
        \cmidrule(lr){2-4}
        \cmidrule(l){5-7}
        & Acc.\,$\uparrow$
        & Rec.\,$\uparrow$
        & F-score$\uparrow$
        & Acc.\,$\uparrow$
        & Rec.\,$\uparrow$
        & F-score$\uparrow$ \\
        \midrule
        $\pi^3$ foreground
        & 0.8430 & 0.7771 & 0.8081
        & \secondbest{0.8323} & 0.7122 & \secondbest{0.7613} \\
        St4RTrack
        & 0.7343 & 0.8054 & 0.7449
        & 0.3177 & 0.7449 & 0.4219 \\
        4DPM
        & \secondbest{0.8590} & 0.8412 & \secondbest{0.8379}
        & 0.5584 & 0.5628 & 0.5605 \\
        POMATO
        & 0.6837 & 0.7286 & 0.6898
        & 0.0921 & 0.3443 & 0.1371 \\
        Trace Anything
        & 0.7318 & \secondbest{0.8512} & 0.7690
        & 0.6296 & \secondbest{0.8400} & 0.7197 \\
        \textbf{COG4D (Ours)}
        & \textbf{0.8969} & \textbf{0.9247} & \textbf{0.9095}
        & \textbf{0.9206} & \textbf{0.8715} & \textbf{0.8954} \\
        \bottomrule
    \end{tabular*}
    \endgroup
    \caption{
        Quantitative comparison on RH20T. Object-aligned (OA) geometry is
        evaluated at $1\,\mathrm{cm}$, whereas scene-grounded (SG) geometry
        is evaluated at $3\,\mathrm{cm}$. OA and SG follow the same evaluation
        definitions used for the Multi-Object Dataset. Scores are compared
        within each protocol.
        Best and second-best per column are shown in bold and underlined.
    }
    \label{tab:rh20t_results}
\end{table}

\begin{table}[!t]
    \centering
    \begingroup
    \small
    \setlength{\tabcolsep}{1.3pt}
    \begin{tabular*}{\linewidth}{@{\extracolsep{\fill}}lcccc@{}}
        \toprule
        Variant
        & Acc.\,$\uparrow$
        & Rec.\,$\uparrow$
        & F-score\,$\uparrow$
        & Rel. $\Delta F$\,$\uparrow$ \\
        \midrule
        \multicolumn{5}{c}{\textit{(a) Object Geometry (OA)}} \\
        \cmidrule(lr){1-5}
        Observed $\pi^3$ foreground
        & 0.8837 & 0.3707 & 0.5071 & -- \\
        Complete canonical geometry
        & \textbf{0.9420} & \textbf{0.8946} & \textbf{0.9174}
        & \textbf{+80.91\%} \\
        \midrule
        \multicolumn{5}{c}{\textit{(b) Scene Grounding (SG)}} \\
        \cmidrule(lr){1-5}
        Observed $\pi^3$ foreground
        & 0.4770 & 0.4940 & 0.4722 & -- \\
        + Complete geometry
        & 0.5561 & 0.6548 & 0.6014 & +27.36\% \\
        + Frame-wise grounding
        & 0.6358 & 0.7238 & 0.6770 & +12.57\% \\
        \shortstack[l]{\textbf{+ Track-Level}\\\textbf{Joint Grounding}}
        & \textbf{0.8911} & \textbf{0.8967} & \textbf{0.8939}
        & \textbf{+32.04\%} \\
        \bottomrule
    \end{tabular*}
    \endgroup
    \caption{
        Framework analysis on the Multi-Object Dataset: (a) object completion
        under object-aligned (OA, $1\,\mathrm{cm}$) evaluation; (b) progressive
        completion and grounding under scene-grounded (SG, $3\,\mathrm{cm}$)
        evaluation. Frame-wise and track-level variants share candidate 3D
        correspondences. Rel. $\Delta F$ denotes the relative F-score gain over
        the preceding row within each panel. OA and SG scores are not directly
        comparable.
    }
    \label{tab:framework_analysis}
\end{table}

\subsection{Comparison with Existing Methods}
\label{sec:comparison}
Tables~\ref{tab:multi_object_results} and \ref{tab:rh20t_results} report the main quantitative comparisons. Additional evaluation on the outdoor V2X-Real benchmark is provided in the supplementary material.

\paragraph{Object Geometry.}
Under OA evaluation at $1\,\mathrm{cm}$, scene-relative scale and pose are
removed, isolating reconstruction quality and coverage over evaluator-supported
object surfaces. COG4D achieves the highest OA F-score on both the Multi-Object
Dataset and RH20T, reaching 0.9174 and 0.9095. These scores exceed the
strongest baseline by 0.1226 and 0.0716 (15.4\% and 8.5\% relative). On the
Multi-Object Dataset, it leads
accuracy and nearly matches the best recall (0.8946 versus 0.9000); on RH20T,
it leads all three OA metrics.

\paragraph{Scene Grounding.}
Under SG evaluation at $3\,\mathrm{cm}$, object-specific scale and pose errors
remain in the metric. COG4D reaches SG F-scores of 0.8939 and 0.8954 on the
Multi-Object Dataset and RH20T, exceeding the strongest baseline by 0.1641 and
0.1341 (22.5\% and 17.6\% relative), respectively, while also leading SG
accuracy and recall on both
benchmarks. Because SG jointly reflects geometry and placement, the controlled
analysis below isolates the grounding contribution. In the supplementary
V2X-Real evaluation, our approach also obtains the highest OA and SG F-scores, at
0.8827 and 0.7939, respectively (Table~\ref{tab:v2x_real_results}).

\paragraph{Qualitative Results.}
\label{sec:qualitative_results}

Figure~\ref{fig:qualitative_results} complements the quantitative evaluation
with one example from the Multi-Object Dataset and one from RH20T. In
the upper Multi-Object example, the same completed canonical object is grounded
at multiple scene-relative poses while retaining one geometry and scale over
time. The lower RH20T example compares methods from a common output viewpoint.
Observation-based outputs retain partial or distorted target surfaces, whereas
COG4D produces a coherent prior-completed object and places it in the
reconstructed scene. Figures~\ref{fig:supp_rh20t_temporal}--\ref{fig:supp_v2x_temporal} show additional sequences from RH20T and V2X-Real.

\paragraph{Framework Analysis.}
\label{sec:framework_analysis}

Benchmark comparisons show end-to-end reconstruction gains but do not isolate their sources. We therefore conduct two controlled analyses on the Multi-Object Dataset (Table~\ref{tab:framework_analysis}). Panel (a) compares the observed $\pi^3$ foreground with the canonical geometry completed by SAM~3D under OA at $1\,\mathrm{cm}$. Panel (b) fixes the SG evaluation at $3\,\mathrm{cm}$ and progressively adds complete geometry, independent frame-wise correspondence grounding, and Track-Level Joint Grounding.

\paragraph{Object Completion.}
The complete representation raises accuracy from 0.8837 to 0.9420,
recall from 0.3707 to 0.8946 (more than doubled), and F-score from 0.5071
to 0.9174. The particularly large recall gain indicates substantially greater
object-surface coverage.

\paragraph{Effect of Track-Level Grounding.}
Complete geometry, frame-wise grounding, and Track-Level Joint Grounding yield successive relative F-score gains of 27.36\%, 12.57\%, and 32.04\%, respectively. With the same completed geometry and candidate correspondences, Track-Level Joint Grounding improves accuracy, recall, and F-score from 0.6358/0.7238/0.6770 to 0.8911/0.8967/0.8939.
If the reconstructed box in Fig.~\ref{fig:qualitative_results}(a) were
shifted along the table, OA would remove the shift by aligning the box
itself. SG aligns the static scene, so the position error remains.

\FloatBarrier

\section{Conclusion}

We introduced COG4D, a framework that extends 4D scene reconstruction beyond
time-indexed observed surfaces toward persistent, object-complete scene
states. Our framework combines an observation-supported environment with
tracked object entities, each represented by one prior-completed canonical geometry,
one scene-relative scale, and time-varying poses. Correspondence-Guided Object
Grounding connects these canonical objects to the reconstruction evidence and
jointly estimates one shared scale and a pose sequence. In a partially
occluded frame, several matches may explain the visible surface at different
scales. As clearer views constrain the shared scale, the solver can revisit
these matches and favor those consistent with the rest of the track.
If no candidate has sufficient 3D support, COG4D omits the object
from that frame and retains its geometry for later observations on the same track.
Across three real-world
domains, COG4D attains the highest F-score under both object-aligned and
scene-grounded evaluation: object completion more than doubles object-aligned
recall ($0.3707\rightarrow0.8946$), and the full COG4D pipeline raises
scene-grounded F-score by 0.1641 and 0.1341 on the two main benchmarks (up to
22\% relative over the strongest baseline). The resulting framework turns
per-frame observations into a persistent, editable 4D representation in which each object
retains one geometry and size while its pose evolves over time.

\clearpage
\section*{Acknowledgments}
This work was supported by Nanyang Technological University, under grant
NTUitive Gap Fund \mbox{NGF-2025-18-033} and RCA with Guangzhou Cloud
Butterfly Technology Co.,~Ltd. We also acknowledge support from the
Zhejiang Leading Innovative and Entrepreneur Team Introduction
\mbox{Program (2024R01007)}.

\pdfbookmark[1]{References}{refs}

\clearpage
\appendix
\renewcommand{\thesection}{S\arabic{section}}
\renewcommand{\thesubsection}{\thesection.\arabic{subsection}}
\setcounter{equation}{0}
\setcounter{table}{0}
\setcounter{figure}{0}
\renewcommand{\theequation}{S\arabic{equation}}
\renewcommand{\thetable}{S\arabic{table}}
\renewcommand{\thefigure}{S\arabic{figure}}
\renewcommand{\theHequation}{supp.\arabic{equation}}
\renewcommand{\theHfigure}{supp.\arabic{figure}}
\renewcommand{\theHtable}{supp.\arabic{table}}
\twocolumn[{\centering\LARGE\bfseries Supplementary Material\par\vspace{11pt}}]
\section{Additional Method Details}
\label{sec:supp_method}

Table~\ref{tab:supp_notation} summarizes the notation used throughout the
paper, grouped according to the main stages of the framework.

\begin{table}[h!t]
    \centering
    \begingroup
    \small
    \setlength{\tabcolsep}{2.5pt}
    \begin{tabular*}{\linewidth}{@{\extracolsep{\fill}}ll@{}}
        \toprule
        Symbol & Meaning \\
        \midrule
        \multicolumn{2}{@{}l}{\textit{Inputs and outputs}}\\
        $\mathcal{V}=\{I_t\}_{t=1}^{T}$ & Input RGB video ($T$ frames) \\
        $\mathcal{P}$,\ $N$ & \shortstack[l]{Object queries;\\number of retained tracks} \\
        $\mathcal{B}$ & Observation-supported environment \\
        $\mathcal{E}_i=(\mathcal{G}_i,s_i,\boldsymbol{\Pi}_i)$ & Persistent state of object $i$ \\
        $\mathcal{G}_i$,\ $s_i$ & \shortstack[l]{Canonical geometry;\\scene-relative scale} \\
        $\boldsymbol{\Pi}_i,(\mathbf{R}_{i,t},\mathbf{t}_{i,t})$ & Pose sequence; rotation and translation \\
        $\mathbf{A}_{i,t}$ & Canonical-to-scene similarity transform \\
        $\mathcal{O}_i$ & Observations where object $i$ is grounded \\
        $\mathcal{S}_t$ & Object-complete scene at observation $t$ \\
        \midrule
        \multicolumn{2}{@{}l}{\textit{Scene decomposition}}\\
        $\mathbf{P}_t$,\ $\Omega$ & Pointmap (camera frame); image lattice \\
        $\mathbf{C}_t\in\mathrm{SE}(3)$ & Camera-to-scene transform \\
        $\mathbf{M}_{i,t}$,\ $\mathbf{M}^{\mathrm{fg}}_t$ & Object mask; union of queried masks \\
        $\mathcal{Q}_{i,t}$ & Partial object observation (lifted points) \\
        $\Phi_{\mathrm{scene}},\Phi_{\mathrm{track}}$ & Frozen $\pi^3$ and SAM~3 models \\
        \midrule
        \multicolumn{2}{@{}l}{\textit{Object completion and grounding}}\\
        $r_i$,\ $\boldsymbol{\Theta}_i^{\mathrm{ref}}$ & Reference observation; placement cues \\
        $\Phi_{\mathrm{comp}},\Phi_{\mathrm{match}}$ & Frozen SAM~3D and MASt3R models \\
        $\mathbf{H}_{i,t}^{\mathrm{init}}$ & Coarse canonical-to-scene initialization \\
        $\mathbf{V}_k$,\ $K$ & Relative-view hypothesis; number of views \\
        $W_{i,t}^{k}$,\ $\mathbf{Z}_{i,t}^{k}$ & Rendered RGB; canonical-point lookup \\
        $\mathcal{M}_{i,t}^{k}$ & Matched pixel pairs $(\mathbf{u},\widetilde{\mathbf{u}},w)$ \\
        $\mathcal{K}_{i,t}^{k}$ & Lifted 3D correspondences $(\mathbf{x},\mathbf{y},w)$ \\
        $\mathcal{C}_{i,t}$,\ $k_{i,t}$ & \shortstack[l]{Supported candidates;\\selected candidate} \\
        \midrule
        \multicolumn{2}{@{}l}{\textit{Track-level optimization}}\\
        $E_{i,t}^{k}$,\ $\rho_{\mathrm{geo}}$ & Normalized geometric cost; robust loss \\
        $E_{\mathrm{temp},i}$,\ $\mathcal{N}_i$ & \shortstack[l]{Temporal regularizer;\\observation triplets} \\
        $\alpha_{i,t}$,\ $\eta_{i,a,b,c}$ & Observation and temporal confidences \\
        $\lambda_{\mathrm{temp}}$,\ $\beta_{\mathrm{rot}}$ & Temporal and rotation balance weights \\
        $\mathcal{L}_i$ & Track-Level Joint Grounding objective \\
        \bottomrule
    \end{tabular*}
    \endgroup
    \caption{Summary of notation used in the main paper.}
    \label{tab:supp_notation}
\end{table}

\paragraph{Correspondence hypotheses.}
For object $i$ at observation $t$, each candidate rendering $k$ defines a
correspondence hypothesis $\mathcal{K}_{i,t}^{k}$ containing multiple weighted
canonical-to-scene 3D point pairs. The candidate views do not introduce
additional observations, geometry, or metric information. Instead, they
provide alternative renderings of the same canonical geometry, improving
correspondence estimation when its initial orientation differs substantially
from the observed object pose. A 2D match contributes to
$\mathcal{K}_{i,t}^{k}$ only when its rendered endpoint can be mapped to a
valid canonical 3D point and its observed endpoint can be mapped to a valid
scene 3D point. Candidates without sufficient 3D correspondence support do
not contribute to the subsequent grounding procedure.

\paragraph{Track-level optimization.}
Candidate assignment alternates with track-level object-state refinement.
Given the current track state, each observation selects the correspondence
hypothesis that is most geometrically consistent with the current shared
scale and object pose. With these assignments fixed, all supported
observations jointly refine a single object scale and the time-varying pose
sequence. The temporal regularizer constrains the pose trajectory during this
joint refinement and consequently influences the candidate assignments in the
next update through the refined track state. This coupling prevents an
individual observation from independently changing the object scale to
accommodate an inconsistent correspondence hypothesis. After optimization,
the complete canonical geometry is stored once and instantiated throughout
the sequence using the estimated object poses.

\section{Evaluation Protocol Details}
\label{sec:supp_protocol}

The main paper summarizes the datasets and the object-aligned (OA) and
scene-grounded (SG) evaluations. Here we specify the dataset-dependent
reference construction and the common evaluator used to obtain the reported
numbers.

\subsection{Multi-View Pseudo-GT Geometry Construction}

COG4D can reconstruct a scene from a single RGB video, but evaluating object
completeness requires a geometric reference with broader surface coverage than
the designated input view. Following 4DPM~\citep{mazur_4dpm_2026}, we therefore
use datasets captured from four temporally aligned and calibrated external
views. For every sequence, one of these RGB streams is selected as the input to
all reconstruction methods, whereas all four views are used only by the
evaluator to construct the pseudo-GT geometry. Their complementary viewpoints
provide substantially more complete observations of the target objects. All
three datasets used in our experiments satisfy this evaluation setting.
Directly fusing the associated depth-camera or LiDAR measurements remains
insufficient because measurement noise and residual cross-view calibration
errors introduce geometric gaps and misalignment. We instead reconstruct a
pointmap from each of the four RGB views using
$\pi^3$~\citep{wang_pi3_2026}, calibrate its metric scale against the
corresponding depth-camera or LiDAR measurements, transform it through the
sensor extrinsics into a shared coordinate system, and fuse the resulting
geometry into a per-frame pseudo-GT reference. Ground-truth masks restrict the
object evaluation to dynamic scene parts, while the remaining static geometry
provides the scene-alignment anchor. The three non-input views are never
exposed to the reconstruction methods, and surfaces unsupported by all four
reference views are excluded from evaluation.

\paragraph{Multi-Object Dataset (7 sequences).}
The Multi-Object Dataset~\citep{mazur_4dpm_2026} captures challenging rigid
multi-object motion using four time-synchronized Azure Kinect cameras. We use
all seven released sequences.

\paragraph{RH20T (100 sequences).}
RH20T records real single-arm manipulation with a calibrated and synchronized
multi-camera RGB-D rig registered to the robot base frame~\citep{fang2024rh20t}.
We select 100 sequences whose target objects satisfy the shape-stability
assumption.

\paragraph{V2X-Real (12 sequences).}
V2X-Real captures outdoor traffic cooperatively from two connected vehicles
and two smart-infrastructure units equipped with LiDAR and cameras
~\citep{xiang2024v2xreal}. We evaluate 12 sequences; their larger spatial
extent motivates the dataset-specific thresholds reported below.

\subsection{Alignment and Surface Metrics}

We evaluate geometry under two complementary alignments. Let
$\widehat{\mathcal G}_{i,t}$ and $\mathcal G^{\mathrm{ref}}_{i,t}$ denote the
predicted and reference point sets of object $i$ at time $t$ within a sequence,
and let $\widehat{\mathcal B}$ and $\mathcal B^{\mathrm{ref}}$ denote the
corresponding static scene geometry. Both protocols use a proper
similarity transformation, estimated as
\begin{equation}
\begin{aligned}
    \operatorname{FitSim3}(\mathcal X,\mathcal Y)
    &=\arg\min_{\substack{s>0,\,\mathbf R\in\mathrm{SO}(3),\,\mathbf t}}
    \\[-2pt]
    &\quad\sum_{\mathbf x\in\mathcal X}
    \rho\!\left(d\!\left(s\mathbf R\mathbf x+\mathbf t,\mathcal Y\right)\right),
\end{aligned}
    \label{eq:supp_sim3_fit}
\end{equation}
where $d(\mathbf x,\mathcal Y)=\min_{\mathbf y\in\mathcal Y}
\|\mathbf x-\mathbf y\|_2$ and $\rho$ denotes trimmed robust fitting. We
initialize the transformation from the point-set extents and principal-axis
hypotheses, then alternate nearest-neighbor association with a proper Umeyama
update. Restricting $\mathbf R$ to $\mathrm{SO}(3)$ excludes reflections.

\paragraph{Object-Aligned Geometry.}
For OA, the corresponding predicted and reference object instances are aligned
independently at every evaluated observation:
\begin{equation}
\begin{aligned}
    \mathbf A^{\mathrm{OA}}_{i,t}
    &=\operatorname{FitSim3}\!\left(
      \widehat{\mathcal G}_{i,t},
      \mathcal G^{\mathrm{ref}}_{i,t}\right),\\
    \widetilde{\mathcal G}^{\mathrm{OA}}_{i,t}
    &=\mathbf A^{\mathrm{OA}}_{i,t}
      \!\left(\widehat{\mathcal G}_{i,t}\right).
\end{aligned}
\label{eq:supp_oa_alignment}
\end{equation}
Here $\mathbf A^{\mathrm{OA}}_{i,t}$ is one independently estimated
similarity transformation for object $i$ at observation $t$. It removes the
object-specific scale and pose, isolating the quality and completeness of the
reconstructed geometry.

\paragraph{Scene-Grounded Geometry.}
For SG, a single sequence-level transformation is estimated exclusively from
the static scene geometry:
\begin{equation}
\begin{aligned}
    \mathbf A^{\mathrm{SG}}
    &=\operatorname{FitSim3}\!\left(
      \widehat{\mathcal B},\mathcal B^{\mathrm{ref}}\right),\\
    \widetilde{\mathcal G}^{\mathrm{SG}}_{i,t}
    &=\mathbf A^{\mathrm{SG}}
      \!\left(\widehat{\mathcal G}_{i,t}\right).
\end{aligned}
\label{eq:supp_sg_alignment}
\end{equation}
The same transformation is applied to every object and timestamp in the
sequence, with no subsequent object- or frame-specific alignment. SG therefore
retains errors in object scale, position, and orientation relative to the
reconstructed scene.

\paragraph{Surface Metrics.}
Let $\widetilde{\mathcal G}$ denote either OA- or SG-aligned object geometry
and $\mathcal G^{\mathrm{ref}}$ its evaluator-supported reference. Following
4DPM, Accuracy measures prediction-to-reference precision, while Recall
measures reference-surface coverage. At distance threshold $\tau$, they are
\begin{equation}
\begin{aligned}
\mathrm{Acc}_{\tau}
&=\frac{1}{|\widetilde{\mathcal G}|}
  \sum_{\hat{\mathbf x}\in\widetilde{\mathcal G}}
  \mathbf{1}\!\left[d(\hat{\mathbf x},\mathcal G^{\mathrm{ref}})<\tau\right],\\
\mathrm{Rec}_{\tau}
&=\frac{1}{|\mathcal G^{\mathrm{ref}}|}
  \sum_{\mathbf x\in\mathcal G^{\mathrm{ref}}}
  \mathbf{1}\!\left[d(\mathbf x,\widetilde{\mathcal G})<\tau\right],\\
\mathrm{F}_{\tau}
&=\frac{2\,\mathrm{Acc}_{\tau}\mathrm{Rec}_{\tau}}
        {\mathrm{Acc}_{\tau}+\mathrm{Rec}_{\tau}}.
\end{aligned}
\label{eq:supp_surface_metrics}
\end{equation}
We set $\mathrm{F}_{\tau}=0$ when the denominator is zero. Missing predictions
or failed alignments receive zero for all three metrics. Scores are
macro-averaged over observations, object instances, and sequences so that long
tracks or long videos do not dominate the reported results.

Multi-Object and RH20T use $\tau_{\mathrm{OA}}=1\,\mathrm{cm}$ and
$\tau_{\mathrm{SG}}=3\,\mathrm{cm}$; V2X-Real uses
$\tau_{\mathrm{OA}}=0.2\,\mathrm{m}$ and
$\tau_{\mathrm{SG}}=0.4\,\mathrm{m}$.

\begin{table*}[t]
    \centering
    \begingroup
    \small
    \setlength{\tabcolsep}{6pt}
    \begin{tabular*}{\linewidth}{@{\extracolsep{\fill}}lcccccccc|cc@{}}
        \toprule
        Method
        & BallPush & BoxSpin & MultiObj1 & MultiObj2 & PanStir & Spin1 & Spin2
        & Mean & Acc. & Rec. \\
        \midrule
        \multicolumn{11}{c}{\textit{(a) Object-Aligned F-score ($1\,\mathrm{cm}$)}} \\
        \midrule
        $\pi^3$ foreground
        & 0.3627 & 0.5296 & 0.6470 & 0.8318 & 0.1898 & 0.4711 & 0.5179
        & 0.5071 & \secondbest{0.8837} & 0.3707 \\
        St4RTrack
        & 0.3968 & 0.7955 & 0.4514 & 0.6608 & 0.0401 & 0.4778 & 0.4189
        & 0.4630 & 0.3585 & 0.6792 \\
        4DPM
        & \secondbest{0.7683} & \textbf{0.9179} & \secondbest{0.8226}
        & \textbf{0.8903} & \secondbest{0.6359} & \secondbest{0.8544}
        & \secondbest{0.6746}
        & \secondbest{0.7948} & 0.7195 & \textbf{0.9000} \\
        POMATO
        & 0.4311 & 0.7175 & 0.6541 & 0.6373 & 0.4597 & 0.6225 & 0.5827
        & 0.5864 & 0.4668 & 0.8071 \\
        Trace Anything
        & 0.4581 & 0.6876 & 0.3191 & 0.6175 & 0.4616 & 0.3706 & 0.4578
        & 0.4817 & 0.3773 & 0.6946 \\
        \textbf{COG4D (Ours)}
        & \textbf{0.8922} & \secondbest{0.9103} & \textbf{0.9247}
        & \secondbest{0.8665} & \textbf{0.9058} & \textbf{0.9536}
        & \textbf{0.9670}
        & \textbf{0.9174} & \textbf{0.9420} & \secondbest{0.8946} \\
        \midrule
        \multicolumn{11}{c}{\textit{(b) Scene-Grounded F-score ($3\,\mathrm{cm}$)}} \\
        \midrule
        $\pi^3$ foreground
        & 0.1543 & 0.6954 & 0.5635 & 0.4164 & 0.4482 & 0.5853 & 0.4423
        & 0.4722 & 0.4770 & 0.4940 \\
        St4RTrack
        & 0.1828 & 0.5453 & 0.5763 & 0.3821 & 0.2523 & 0.6050 & 0.6796
        & 0.4605 & 0.4584 & 0.5182 \\
        4DPM
        & 0.6640 & \secondbest{0.8785} & 0.5618 & \secondbest{0.7239}
        & 0.5522 & \textbf{0.9859} & \secondbest{0.7421}
        & \secondbest{0.7298} & \secondbest{0.7917} & \secondbest{0.7008} \\
        POMATO
        & 0.4067 & 0.8079 & 0.7221 & 0.5786 & 0.4500 & 0.6778 & 0.4694
        & 0.5875 & 0.5989 & 0.6335 \\
        Trace Anything
        & \textbf{0.9202} & 0.3876 & \secondbest{0.8328} & 0.5297
        & \secondbest{0.7270} & 0.7512 & 0.5369
        & 0.6693 & 0.7815 & 0.6370 \\
        \textbf{COG4D (Ours)}
        & \secondbest{0.9137} & \textbf{0.9020} & \textbf{0.9730}
        & \textbf{0.7832} & \textbf{0.7852} & \secondbest{0.9324}
        & \textbf{0.9678}
        & \textbf{0.8939} & \textbf{0.8911} & \textbf{0.8967} \\
        \bottomrule
    \end{tabular*}
    \endgroup
    \caption{\textbf{Per-sequence results on the Multi-Object Dataset.}
    F-score on each of the seven sequences under \emph{(a)} object-aligned
    (OA, $1\,\mathrm{cm}$) and \emph{(b)} scene-grounded (SG, $3\,\mathrm{cm}$)
    evaluation; the last three columns report mean F-score, accuracy, and
    recall over the sequences. All metrics are higher-is-better ($\uparrow$);
    \textbf{best} and \underline{second-best} per column are highlighted.}
    \label{tab:multi_object_per_sequence}
\end{table*}

\begin{table}[t]
    \centering
    \begingroup
    \small
    \setlength{\tabcolsep}{1.5pt}
    \begin{tabular*}{\linewidth}{@{\extracolsep{\fill}}lcccccc@{}}
        \toprule
        Method
        & \multicolumn{3}{c}{\shortstack{Object-Aligned\\Geometry}}
        & \multicolumn{3}{c}{\shortstack{Scene-Grounded\\Geometry}} \\
        \cmidrule(lr){2-4}
        \cmidrule(l){5-7}
        & Acc.\,$\uparrow$
        & Rec.\,$\uparrow$
        & F-score$\uparrow$
        & Acc.\,$\uparrow$
        & Rec.\,$\uparrow$
        & F-score$\uparrow$ \\
        \midrule
        $\pi^3$ foreground
        & 0.7290 & 0.5423 & 0.6219
        & 0.6259 & 0.3738 & 0.4681 \\
        St4RTrack
        & 0.5867 & 0.7299 & 0.6505
        & 0.5269 & 0.3107 & 0.3909 \\
        4DPM
        & 0.8199 & 0.7953 & 0.8074
        & 0.7503 & 0.5826 & 0.6564 \\
        POMATO
        & 0.6122 & 0.5833 & 0.5974
        & 0.4910 & 0.3910 & 0.4353 \\
        Trace Anything
        & 0.7321 & 0.6532 & 0.6904
        & 0.5288 & 0.4167 & 0.4662 \\
        \textbf{COG4D (Ours)}
        & \textbf{0.9136} & \textbf{0.8539} & \textbf{0.8827}
        & \textbf{0.9173} & \textbf{0.6998} & \textbf{0.7939} \\
        \bottomrule
    \end{tabular*}
    \endgroup
    \caption{\textbf{Evaluation on outdoor autonomous-driving scenes (V2X-Real).}
        Accuracy, recall, and F-score under object-aligned (OA, $0.2\,\mathrm{m}$)
        and scene-grounded (SG, $0.4\,\mathrm{m}$) evaluation; all are
        higher-is-better ($\uparrow$) and \textbf{best} per column is in bold.
        Scores measure agreement with the evaluator-supported reference; the
        larger scene scale motivates the relaxed thresholds, and OA and SG are
        compared only within their own protocol.
    }
    \label{tab:v2x_real_results}
\end{table}

\section{Additional Quantitative Results}
\label{sec:supp_results}

While the main paper reports aggregate scores, this section analyzes the
per-sequence and autonomous-driving results to identify the sources of the
observed improvements. Object-aligned (OA) evaluation removes object scale and
pose and isolates the geometry produced by object completion, whereas
scene-grounded (SG) evaluation retains scale and placement and reflects the
quality of Track-Level Joint Grounding. All evaluations follow the common
protocol of Section~\ref{sec:supp_protocol}.

\subsection{Per-Sequence Results on Multi-Object}
\label{sec:supp_per_sequence}

For each of the seven Multi-Object sequences, we report F-scores under both
protocols together with mean accuracy and recall
(Table~\ref{tab:multi_object_per_sequence}).

\paragraph{Object-aligned evaluation.}
Under OA, the effect of completion appears in recall. The observed $\pi^3$
foreground reaches a high mean accuracy (0.8837) but a low mean recall (0.3707):
it reconstructs the visible surfaces precisely yet leaves unobserved regions
empty. Our method reaches a comparable accuracy (0.9420) with a much higher
recall (0.8946), and this advantage is largest under strong occlusion, where
visible evidence is scarce; on PanStir, for example, our OA F-score is 0.9058
against 0.1898 for the observed foreground. Our method obtains the best OA
F-score on five of the seven sequences and the second best on the remaining two.

\paragraph{Scene-grounded evaluation.}
Under SG, our method obtains the best F-score on five sequences and the second
best on two, and the highest mean accuracy and recall (0.8911 and 0.8967). The
balance between accuracy and recall indicates that the grounded objects are both
accurately and completely placed across the track rather than aligned only on
average, consistent with the effect of Track-Level Joint Grounding isolated in
the main-paper ablation.

\subsection{Outdoor Autonomous-Driving Scenes (V2X-Real)}
\label{sec:supp_v2x}

Because our method is training-free and uses a single configuration across
datasets, we evaluate the same pipeline, without modification, on all 12 outdoor
autonomous-driving sequences of V2X-Real (Table~\ref{tab:v2x_real_results};
Section~\ref{sec:supp_protocol}). Its reference is sensor-supported and partial
rather than watertight ground-truth
geometry, so scores cover only surfaces supported by the evaluator-side
observations.

\paragraph{Object-aligned evaluation.}
Under OA, our method leads all three metrics (0.9136 accuracy, 0.8539 recall,
and 0.8827 F-score), ahead of the strongest baseline, 4DPM (0.8074 F-score).
The observed $\pi^3$ foreground has the lowest recall (0.5423), indicating that
its reconstructed vehicles remain geometrically incomplete on outdoor scenes.

\paragraph{Scene-grounded evaluation.}
Under SG, our method again leads all three metrics (0.9173 accuracy, 0.6998
recall, and 0.7939 F-score), ahead of the strongest baseline, 4DPM (0.6564
F-score). The lower scene-grounded scores of the baselines reflect residual
errors in object scale and placement that a single scene-level alignment
preserves, whereas the completed, jointly grounded objects keep a consistent
scale and pose. Overall, the object-complete, scene-grounded representation
remains effective at a much larger scene scale and in a domain for which the
pipeline was not tuned.

\begin{figure*}[h!t]
    \centering
    \includegraphics[width=\textwidth]{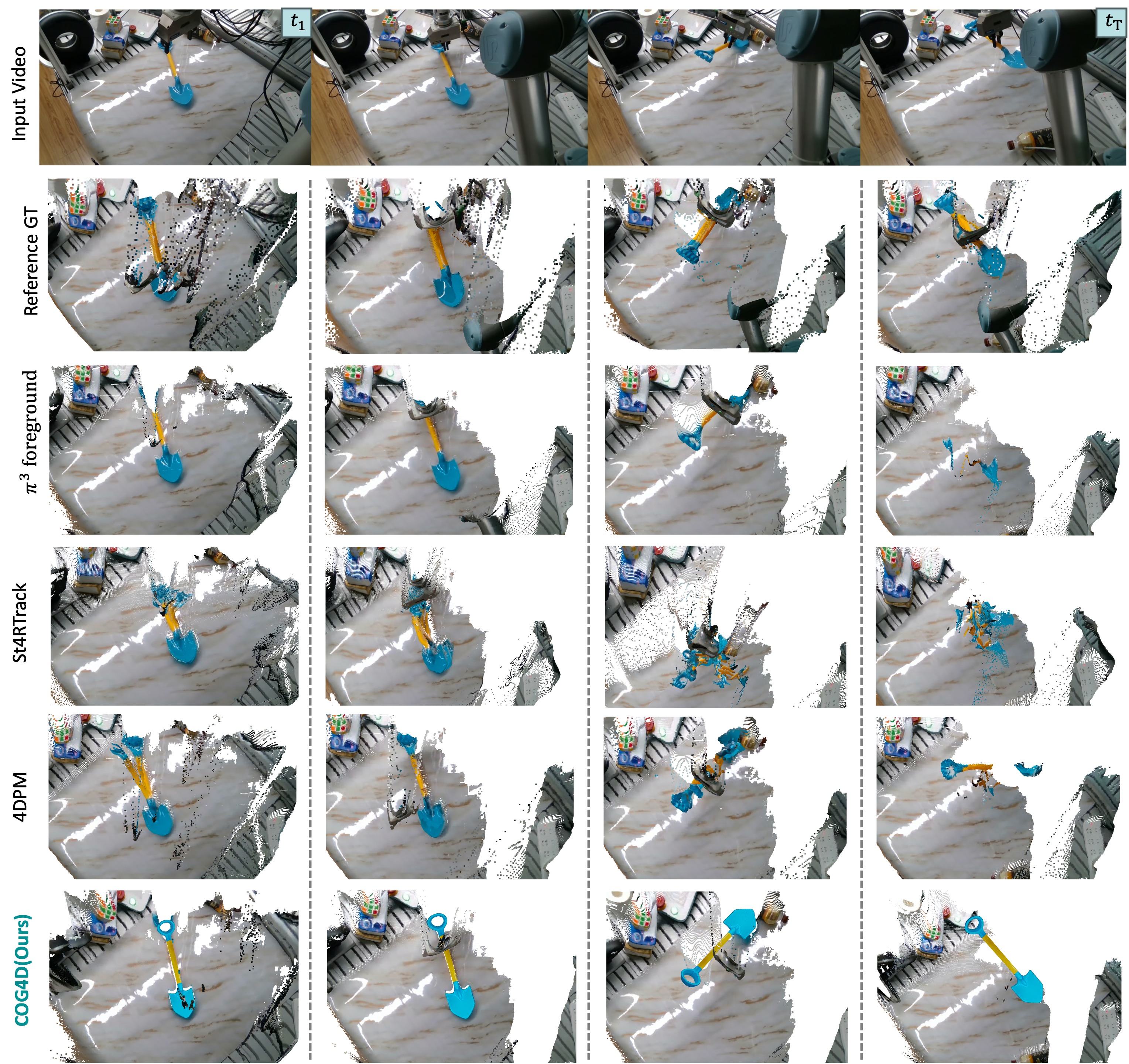}
    \caption{\textbf{Temporal comparison on RH20T (shovel manipulation).}
    Rows from top to bottom: the input RGB observations at four timestamps
    ($t_1$ to $t_T$); the evaluator-supported reference geometry; the $\pi^3$
    foreground, St4RTrack, and 4DPM reconstructions; and COG4D (Ours). The shovel
    is lifted and rotated by the arm and is intermittently occluded by the robot
    and the camera housing. As visibility drops, the three observation-based
    reconstructions thin out and break into disconnected fragments, and their
    recovered spatial extent changes from frame to frame. COG4D instead grounds
    one prior-completed canonical shovel: its ring handle, shaft, and
    blade---including surfaces never cleanly visible in any single frame---remain
    coherent and identically sized throughout, while only the scene-relative pose
    follows the manipulation. The sequence shows an object-complete,
    scene-grounded, and temporally persistent 4D reconstruction under heavy
    partial observation.}
    \label{fig:supp_rh20t_temporal}
\end{figure*}

\begin{figure*}[p]
    \centering
    \includegraphics[width=\textwidth]{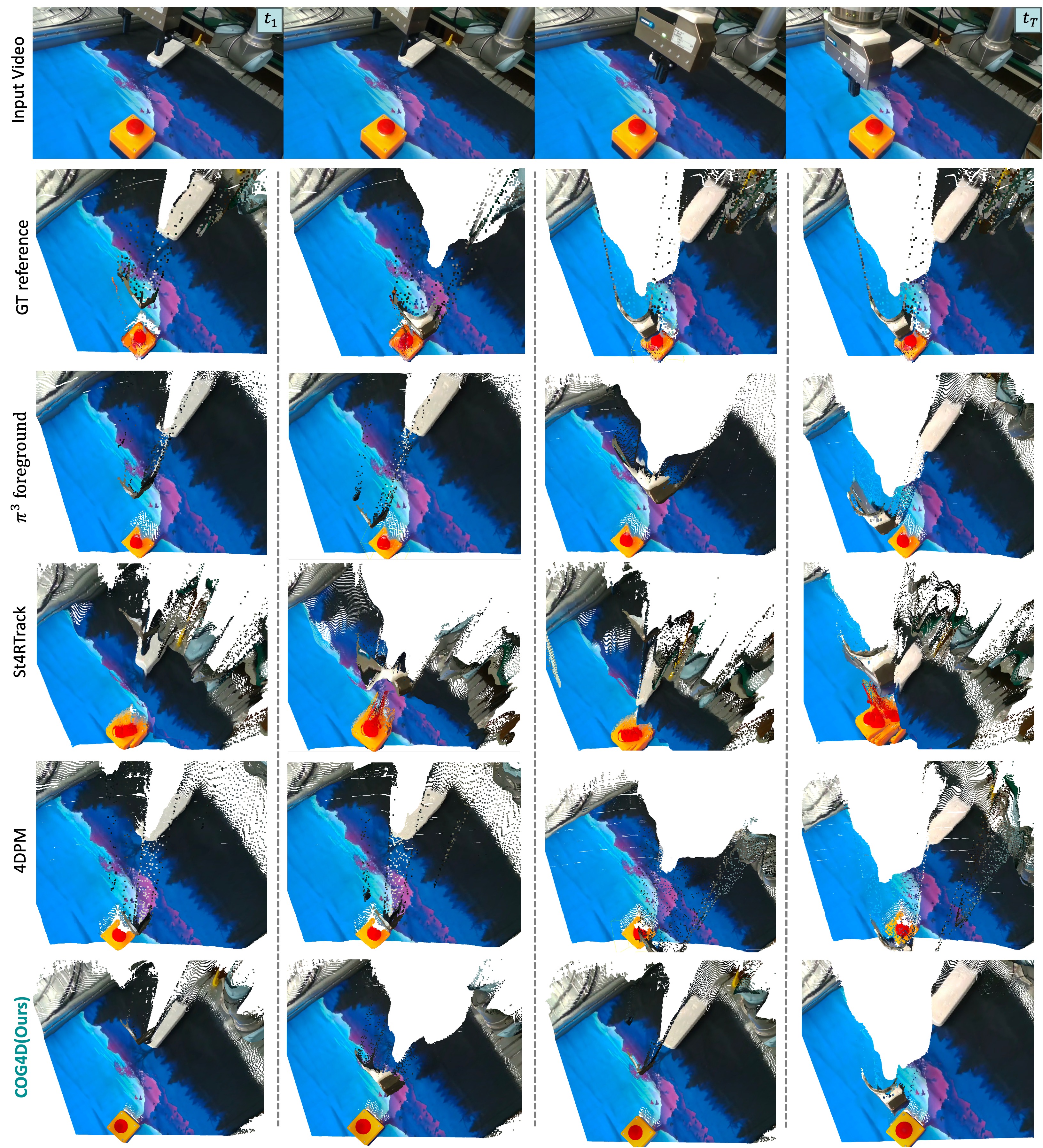}
    \caption{\textbf{Additional temporal comparison on RH20T (button manipulation).}
    Rows follow the same order as Figure~\ref{fig:supp_rh20t_temporal}: input,
    evaluator-supported reference, $\pi^3$ foreground, St4RTrack, 4DPM, and COG4D
    (Ours). The robot end effector descends onto a small target button, which is
    seen only partially and against strong background clutter and sensor noise.
    The three observation-based reconstructions accordingly reduce the small
    target to a partial, noisy patch and break up the geometry around it as the
    effector approaches. COG4D keeps a single prior-completed object with fixed
    geometry and scale, grounding only its pose, so the button stays coherent and
    correctly seated on the work surface throughout the sequence. The two RH20T
    examples together show that the object-complete representation persists under
    both large object motion and severe occlusion.}
    \label{fig:supp_rh20t_temporal_second}
\end{figure*}

\begin{figure*}[h!t]
    \centering
    \includegraphics[width=\textwidth]{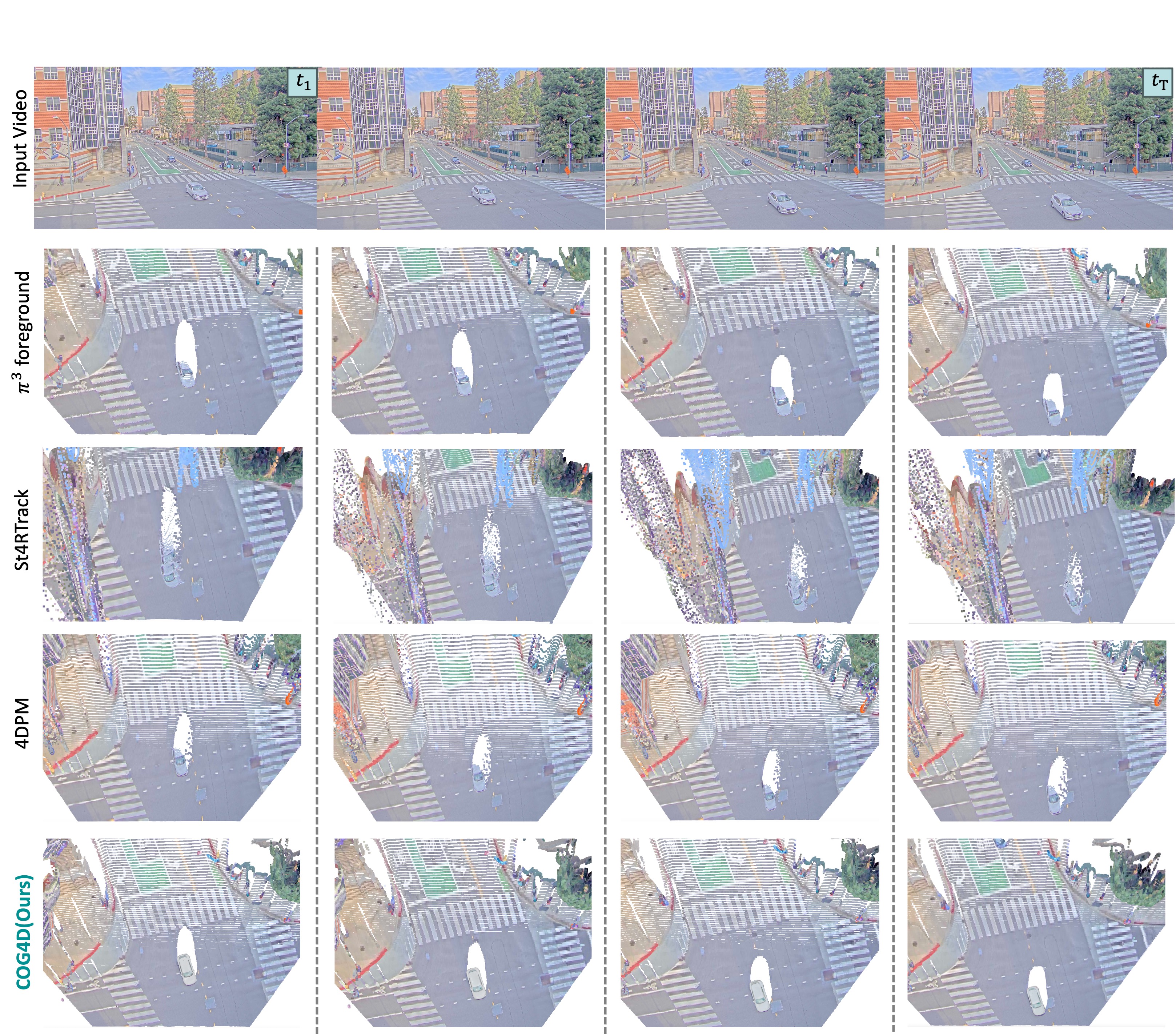}
    \caption{\textbf{Temporal comparison on V2X-Real (vehicle at an intersection).}
    Rows from top to bottom: the input RGB observations at four timestamps
    ($t_1$ to $t_T$); the $\pi^3$ foreground, St4RTrack, and 4DPM
    reconstructions; and COG4D (Ours). No evaluator-reference row is shown, as
    V2X-Real provides only partial, sensor-supported geometry. Because the target
    footprint is small and its visible surfaces change with viewpoint, the three
    observation-based reconstructions render the vehicle as an incomplete,
    amorphous cluster of points with no stable extent. COG4D grounds one
    prior-completed canonical vehicle in the reconstructed intersection,
    preserving its shape and scale while updating only its scene-relative pose
    along the trajectory, so the vehicle remains a recognizable, correctly scaled
    car at every timestamp. The same object-complete, scene-grounded behavior
    therefore holds from tabletop manipulation to outdoor autonomous driving under
    one training-free pipeline.}
    \label{fig:supp_v2x_temporal}
\end{figure*}

\section{Additional Qualitative Results}
\label{sec:supp_qualitative}

The quantitative results measure geometric completeness and scene grounding
separately; the figures in this section make both visible along a track. In
every figure, the top strip shows the input RGB observations at four timestamps
($t_1,\dots,t_T$), and each row below shows one reconstruction method---or, where
available, the evaluator-supported reference---at the same timestamps under a
shared output viewpoint, crop, and geometric representation, with COG4D in the
bottom row. This arrangement lets a single method's object geometry be followed
as visibility changes. Examples are chosen to span the principal difficulty
factors of the partial-observation regime---large object motion, severe
occlusion, and small scene footprint---under a rule fixed before inspecting any
reconstruction, rather than by reconstruction score.

\subsection{Manipulation Sequences on RH20T}

We show two RH20T manipulation sequences in which the target is repeatedly
occluded by the robot arm and end effector
(Figures~\ref{fig:supp_rh20t_temporal} and \ref{fig:supp_rh20t_temporal_second}). Each figure has six rows: the input
observations, the evaluator-supported reference, the three observation-based
baselines ($\pi^3$ foreground, St4RTrack, and 4DPM), and COG4D. They isolate the
property that separates an object-complete representation from an
observation-bound one: as the visible evidence changes from frame to frame, the
three baselines lose or fragment the object, because each frame re-estimates only
the surfaces it can see, whereas COG4D re-poses a single canonical geometry that
was completed once for the whole track. The object therefore keeps the same
shape and scale across timestamps and changes only its scene-relative pose, so
surfaces unobserved at a given frame remain present and consistent.

\subsection{Outdoor Autonomous Driving: V2X-Real}

We extend the same comparison to an outdoor autonomous-driving scene from
V2X-Real (Figure~\ref{fig:supp_v2x_temporal}), produced by the same training-free
pipeline without modification. Because V2X-Real provides only partial,
sensor-supported geometry rather than a watertight reference, the figure omits
the reference row and shows five rows: the input observations, the three
baselines ($\pi^3$ foreground, St4RTrack, and 4DPM), and COG4D. A single vehicle
crosses a large intersection and occupies only a small, strongly view-dependent
image region; all results are shown from a common top-down viewpoint.

\FloatBarrier

\end{document}